\documentclass[times, review, 10pt]{elsarticle}

\usepackage{amssymb}
\usepackage{amsmath}
\usepackage{amsfonts}
\usepackage{algorithm}
\usepackage{array}
\usepackage{textcomp}
\usepackage{stfloats}
\usepackage{url}
\usepackage{verbatim}
\usepackage{graphicx}
\usepackage[noend]{algpseudocode}
\usepackage{booktabs} 
\usepackage{tabularx}
\usepackage{multirow}
\usepackage{adjustbox}
\usepackage{float}
\usepackage{makecell}
\usepackage{amssymb}
\usepackage{amsthm}
\newtheorem{theorem}{Theorem}

\newtheorem{assumption}{Assumption}
\usepackage[figuresright]{rotating}
\usepackage{xcolor}
\usepackage{subcaption}

\journal{Pattern Recognition}

\begin{document}

\begin{frontmatter}



\title{Fast and Interpretable Sequence Classification \\ through Lazy Rule Learning}

        \author[a]{Pengju Li}
		\ead{pj\_li@qq.com}
        
		\author[a]{Xinying Liu}
		\ead{72317011@mail.dlut.edu.cn}
        
	    \author[a]{Mudi Jiang}
        \ead{792145962@qq.com}	
        
		\author[b]{Lianyu Hu}
		\ead{lyhu@haut.edu.cn}
		
		\author[a]{Zengyou He\corref{mycorrespondingauthor}}
		\ead{zyhe@dlut.edu.cn}
		\cortext[mycorrespondingauthor]{Corresponding author}

		\address[a]{School of Software, Dalian University of Technology, Tuqiang Road, Dalian, China.}
		\address[b]{College of Information Science and Engineering, Henan University of Technology, Lianhua Street, Zhengzhou, China.}
\begin{abstract}
Sequence classification is a crucial pattern recognition issue with many applications in various domains. However, existing methods primarily focus on improving the predictive accuracy, with only a few attempts to enhance interpretability. These approaches are often hindered by high computational cost in classifier construction, difficulty in providing precise explanations for each individual sequence, etc. To address these issues, we propose a fast and interpretable sequence classification method that independently learns the local optimal rule for each test sequence using a lazy learning strategy. Each rule is only made up of one short and discriminative subsequence and its corresponding class label, offering a more accurate and transparent classification decision. Extensive experiments on real-world data sets demonstrate that our method achieves competitive predictive performance while offering more concise explanations and favorable computational efficiency compared with existing interpretable sequence classification approaches.
\end{abstract}


\end{frontmatter}


\section{Introduction}
    Sequence classification is highly demanded in various fields, including genomics, financial markets, medical diagnostics and so on \cite{10.1145/1882471.1882478}. Current sequence classification methods typically focus on improving predictive performance, however, the lack of model transparency limits their applications in many critical decision-making scenarios \cite{rudin2022interpretable}. Interpretable models, with their transparency and ease of understanding in classification and decision-making processes, are highly desirable compared to those black-box models \cite{10.1145/3531146.3534639}.
    
    \par
    Recently, some interpretable classification methods \cite{9411677,collery2023neuralbased,ghosh2022efficient} for discrete sequences have been proposed. Despite their differences on using distinct interpretable models (e.g., trees, rules, prototypes), all these existing methods adopt an eager learning strategy. That is, based on the training sequences, a concise interpretable model is first constructed and then unlabeled sequences are classified into different classes using the learned model. Such methods can provide an overall description and summarization for the training data in terms of various interpretable models.  
    \par
    However, such eager classifiers often incur high computational cost on fitting the model since they intend to provide a global explanation and description. During classification, although these methods provide global interpretable models, their limitations in capturing local patterns often lead to difficulties on offering a precision explanation for each individual sequence. In particular, for imbalanced data sets, the global model may fail to provide sufficient illustrations for sequences from specific classes, thereby weakening interpretability.
    \par
    The lazy classification model \cite{ZHU20082980}, as an alternative approach, does not require constructing classifiers (such as decision trees) during the training phase. Instead, it delays the model construction until the prediction time. The lazy learning approach has several potential advantages in the context of interpretable classification. Firstly, it can provide a personalized prediction for each unlabeled sequence, making it possible to generate a more concise explanation at the prediction stage. Secondly, it is generally a challenging task to construct a classifier that is both accurate and interpretable in the training stage. While in the prediction phase of a lazy classifier, it is possible to improve these two metrics simultaneously since we only focus on one unlabeled sequence. Finally, we can reduce the entire computational cost through carefully elaborating the interpretable model construction procedure at the prediction phase. 
    \par
    Based on above observations, we propose a fast and interpretable sequence classification algorithm that adopts a lazy learning strategy to identify a best-matching rule for explaining and predicting each unlabeled sequence. During the training phase, all \textit{k}-mers that are less than a specified length are extracted from the training sequences using a sliding window, and the frequency of each \textit{k}-mer's occurrence in different classes is counted. To speed up the lookup process, each \textit{k}-mer and its frequencies in all classes are stored in a hash table. To classify an unlabeled sequence in an interpretable manner, all \textit{k}-mers within the same length limit are extracted from the target sequence and the goodness of each \textit{k}-mer is evaluated according to a scoring function. Ultimately, the best \textit{k}-mer is selected as the condition of a classification rule, with the most frequent class as the label of the corresponding rule. The rules generated through lazy learning focus more on the features of the test sequences, overcoming the issue where eager learning methods may fail to cover less frequent features in the training set when generating interpretable rules.

    \par

    In summary, the key contributions of this paper are as follows:
    \begin{itemize}
        \item We propose an interpretable method for sequence classification based on a lazy learning strategy, where the generated rules are more accurate and interpretable.
        \item Theoretical analysis shows that the probability of assigning the unlabeled sequence to a randomly chosen class is very low when the best-matching rule is sufficiently discriminative. This means that the best rule obtained in a lazy manner will not over-fit the target unlabeled sequence and we can bound the generalization error to some extent. 
        \item Extensive experimental results show that our method has advantages in terms of both running efficiency and classification accuracy over the state-of-the-art interpretable sequence classifiers.
    \end{itemize}
    The structure of this paper is as follows: Section \ref{sect:rw} reviews and discusses related research methods; Section \ref{sect:m} provides a detailed introduction to the proposed sequence classification algorithm; Section \ref{sect:e} presents experimental results based on real data sets; Section \ref{sect:c} concludes the paper and discusses future research directions.
\section{Related work}
\label{sect:rw}
\subsection{Interpretable sequence classification}
    To address the sequence classification issue, various algorithms have been proposed from different aspects, as summarized in \cite{10.1145/1882471.1882478}. Among these methods, the feature-based approach \cite{EXARCHOS2008467} first transforms sequences into vectors and then employs standard classification algorithms such as support vector machine to build the model. On the other hand, after choosing a proper distance metric such as edit distance between sequences, the distance-based method can employ classifiers such as $k$-nearest neighbors \cite{kataria2013review} to fulfill the classification task. Finally, the model-based method \cite{bicego2004similarity} develops probabilistic models for fitting sequences from different classes.  Although these existing methods have achieved great success with respect to the predictive accuracy, most of them cannot provide an explainable classification result for each unlabeled sequence. 
    \par
    Along another research direction, research efforts have been made to develop interpretable classification models for illustrating the prediction result of vectorial data. Current interpretable classification methods mainly include prototype-based, tree-based, and rule-based approaches in regard to the interpretable model employed. The prototype-based approach \cite{hofmann2014learning} identifies a minimal prototype set from training samples and then compares  the given test sample with prototypes to conduct the interpretable classification. The tree-based approach \cite{zhang2024prioritizing} tries to build a concise decision tree that is as small as possible in size so that the corresponding decision rules are more explainable. The rule-based approach \cite{10.1145/2939672.2939874} makes decisions using explicit if-then rules, offering an intuitive reasoning process. Here we would like to highlight the fact that most of these interpretable classifiers are developed for handling structured vector data. 
    \par
    In recent years, some studies have focused on developing interpretable classification models for sequential data, aiming to fill the gap in interpretable sequence classification. These models are primarily based on prototypes, with some also employing tree-based and rule-based methods. The prototype-based approach combines prototype extraction with model learning, which utilizes the similarity between the input sequences and a set of trainable prototypes, to explain the prediction results \cite{JMLR:v24:21-0899,zhang2023learning, ming2019interpretable}. Prototypes, as representative samples of data, can capture core features, but they often fail to provide intuitive explanations on why one sequence is assigned to a specific class. SeqDT \cite{9411677} adaptively selects the most discriminative subsequences to construct a decision tree. However, it does not consciously control the tree size, which may lead to the generation of very large decision trees that are hard to interpret. CR2N \cite{collery2023neuralbased} and DISC \cite{shvo2021interpretable} are examples of approaches that learn classification rules from sequential data. CR2N captures local or global patterns in sequences using a convolutional neural network, while DISC extracts fixed patterns through a finite state automata. These patterns are both discriminative and interpretable, playing a key role in the construction of rules for sequence classification. Overall, all these existing interpretable sequence classification algorithms adopt an eager learning strategy, that is, learning a concise model from the set of training sequences for both training set description and future prediction.  
    
\subsection{Personalized lazy classification}
    Lazy classification algorithm \cite{zhang2007ml} delays the hypothesis or inductive process for training instances. It only generates a personalized classification decision when a test instance is given, without pre-constructing a classifier. Typical examples are nearest neighbor \cite{kataria2013review} or instance-based \cite{9333560} learning algorithms.
    \par
    Unlike the standard divide-and-conquer strategy for constructing decision trees, LazyDT \cite{friedman1996lazy} builds a decision tree for each test instance individually. In fact, it only needs to construct a single decision path without the need of complex pruning strategies, demonstrating considerable flexibility. The idea of mining a single decision path for each test instance can be easily extended to lazy rule learning, such as in LBR \cite{zheng2000lazy} and LAC \cite{Veloso2006Lazy}. LBR dynamically constructs classification rule for each test instance. The condition part of a rule is based on attribute values of the instance, while the classification part uses a local Naive Bayes classifier, thereby reducing the dependencies among attributes. A greedy search strategy is employed to optimize rules and improve classification accuracy. LAC projects training data based on the features of each test instance, creating a relevant subset from which class association rules are mined. The rule with the highest information gain is selected for classification, ensuring personalization and effectiveness of prediction.
    \par
    Our method is also a lazy classification method. However, it is distinct from these existing classifiers at least in two aspects. First of all, our classification algorithm is developed for classifying discrete sequences by incorporating special characteristics of sequences. In contrast, existing classifiers are only applicable to vector data, their extensions to sequence classification is a non-trivial task. Secondly, in our method, we record all $k$-mers that are less than a specified length and count their distributions in advance. Such a preprocessing step indicates that our method is a semi-lazy approach, making it distinct from existing fully lazy approaches. 
    
\subsection{Instance-centric rule learning}
    Traditional rule learning algorithms aim to mine decision rules that cover as many training instances as possible, but this approach may fail to discover the global optimal rule for some training instances \cite{10.1145/2939672.2939874,qiao2021learning,ignatiev2021scalable}. However, instance-centric classification rules can provide the independent best explanation for each training instance, resulting in a more complete rule set and higher classification accuracy.

    HARMONY \cite{1704802} is an instance-centric rule generation method which focuses on mining the highest confidence covering rule for each training instance and constructing a decision set by merging these rules. Since each training instance is typically covered by multiple rules, such diversity effectively enhances generalization ability of model. Additionally, various efficient pruning methods are employed to enhance the quality of the decision set while also ensuring its completeness. LORD \cite{Huynh2023EfficientLO} is a local optimal rule discovery algorithm which uses the frequent itemset mining tool N-lists \cite{DENG20155424} to efficiently discover the local optimal rule of each training instance through a greedy search. When a new instance appears, the best covering rule is selected for classification. After filtering rules, most training instances may share the same local optimum rule, but this approach generates more rules compared to traditional methods, thereby enhancing the classification performance of the model.
    \par
    Our method shares some similarities with the above methods in the sense that all try to seek a best rule for each instance. However, the main difference is that our method does not need the training procedure for rule generation on each training instance, thereby improving its running efficiency. 

\section{Method}
\label{sect:m}
\subsection{Notation}
    \begin{table}[tp]
        \centering
        \caption{Summary of notations.}
        \setlength{\tabcolsep}{4mm}{
        \begin{tabular}{cc}
            \toprule
                Notation & Definition\\
            \midrule
            \(E\)	& Set of distinct items \(\{e_1,e_2,\dots ,e_t\}\)\\
            \(s\)	& An ordered list of items \(\langle \sigma_1, \sigma_2, \dots, \sigma_l \rangle\) \\
            \(s[p,q]\)	& Subsequence of \(s\), \( \langle \sigma_p, \sigma_{p+1}, \dots, \sigma_q \rangle\) \\
            \(D\)	& Training set \(\{(s_1,y_1),(s_2,y_2),\dots ,(s_n,y_n)\}\)\\
            \(T\)	& Test set \(\{s_1,s_2,\dots ,s_m\}\)\\
            \(y_i\)   & Class label of sequence \(s_{i}\) \\
            \(C\)	& Set of class labels \(\{c_1,c_2,\dots ,c_d\}\)\\
            \(r\)	& Subsequence-class pair \((s[p,q],c)\)\\
            \bottomrule     
        \end{tabular}}
        \label{tab:notation}
    \end{table}
    Some notations employed in this paper are summarized in Table~\ref{tab:notation}. Given a finite set $E = \{e_1, e_2, \ldots, e_t\}$ of $t$ distinct items, an item is a discrete symbol that serves as the atomic unit of a sequence. A sequence $s = \langle\sigma_1, \sigma_2, \ldots, \sigma_l\rangle$ of length $l$ is an ordered list in which each item in $s$ is chosen from $E$. For a sequence \( s \), \( s[p, q] = \langle \sigma_p, \sigma_{p+1}, \dots, \sigma_q \rangle\ \) is used to denote its contiguous subsequence starting at the \( p \)-th position and ending at the \( q \)-th position, where \( q \geq p \) and the length of the subsequence is \( q - p + 1 \). Specifically, when the subsequence length is exactly \( k \), it is called a \( k \)-mer. A labeled sequence data set \( D = \{(s_1, y_1), (s_2, y_2), \dots, (s_n, y_n)\} \), which consists of \( n \) records, serves as the training set, where each record consists of a sequence \( s_i \) and its corresponding label \( y_i \). The label \( y_i \) belongs to a set \( C = \{c_1, c_2, \dots, c_d\} \), which includes \( d \) distinct class labels. The test set \( T = \{s_1, s_2, \dots, s_m\} \) is composed of \( m \) unlabeled sequences. A rule \( r = (s[p,q], c) \) consists of a subsequence \(s[p,q]\) and its associated label \( c \), which can be represented in the form \( s[p,q] \to c \).

    \begin{figure}[tb]
        \centering
        \includegraphics[width=\textwidth]{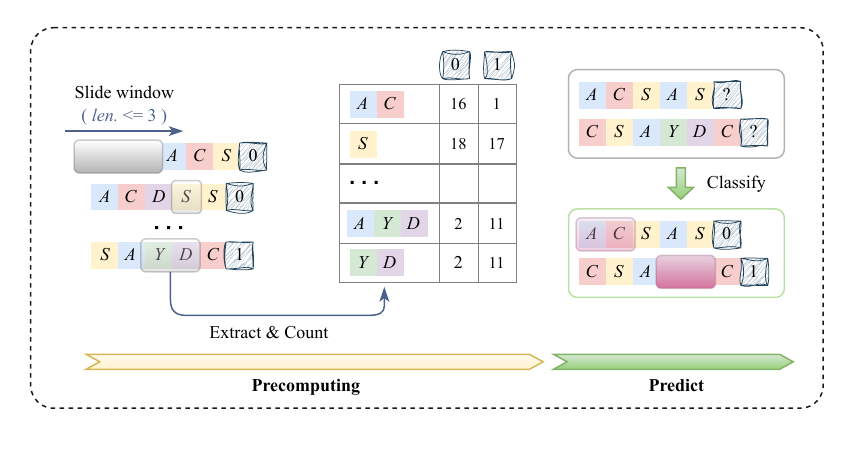}
        \caption{Overview of the proposed lazy interpretable sequence classification framework, consisting of a pre-computing stage (left) and a prediction phase (right).} \label{fig:overview}
    \end{figure}
    
\subsection{Algorithm}
    \label{sec:algorithm}

    As illustrated in Figure~\ref{fig:overview}, the overall framework of our proposed method consists of two phases: pre-computing and prediction. In the pre-computing stage, sliding windows of all lengths up to a specified maximum are applied to each training sequence to extract all possible unique $k$-mers, which are then counted and organized into a class-wise frequency table, implemented as a hash table. In the prediction phase, the same sliding windows are applied to each test sequence to extract its unique $k$-mers, which are then matched against the precomputed frequency table to generate a candidate rule set. The rule with the highest score is selected as the local optimal rule to predict the label of the test sequence.

    Unlike eager classifiers, our algorithm does not build an explicit classifier from the training set. Instead, it delays this process until a test sequence is provided. At the same time, we adopt a semi-lazy strategy by precomputing the frequencies of crucial subsequences across different classes in the training set. For each test sequence, we extract the subsequence with the strongest discriminative ability and form a rule with its corresponding label. These rules not only accurately classify sequences but also provide good interpretability.

\begin{algorithm}[!ht]
        \caption{\textsc{Lazy Interpretable Sequence Classification}}
        \label{alg:LISC}
        \renewcommand{\algorithmicrequire}{\textbf{Input:}}
        \renewcommand{\algorithmicensure}{\textbf{Output:}}
        \begin{algorithmic}[1]
        \Require Training set $D$, test set $T$, label set $C$, maximal length of $k$-mer $u$, weight factor $\alpha$
        \Ensure Label list $L$ for sequences in $T$
        \State Initialize hash table $DHT$
        \State Initialize rule set $R = \emptyset $
        \State Initialize label list $L$ of size $|T|$ 

        \For{each $seq_{train},label_{train}$ in $D$}
            \State $K = \text{generateKmers}(seq_{train}, u)$ 
            \For{each $kmer$ in $K$}
                \State $DHT[kmer][label_{train}] \mathrel{+}= 1$
            \EndFor
        \EndFor
        \For{each $seq_{test}$ in $T$}
            \State $K = \text{generateKmers}(seq_{test}, u)$
            \State $R_s = K \times C$
            \For{each $r$ in $R_s$}
                \State Calculate $score$ for $r$ according to Equation~\eqref{eq:function}  
            \EndFor
        \State Select rule $r_{max}$ with the maximum $score$            \If{$r_{max}.score > 0$}
                \State $L[\text{getIndex}(seq_{test})] = r_{max}.label$
                \State $R.\text{add}(r_{max})$
            \EndIf
        \EndFor
        \For{each index $idx$ with empty value in $L$}
            \For{each $r$ in $R$}
                \State $lcs = \text{LCS}(r.kmer,T[idx])$
                \State $score_{new} = r.score \times lcs/|r.kmer|$
            \EndFor
            \State Select rule $r_{max}$ with the maximum $score_{new}$   
            \State $L[idx] = r_{max}.label$
        \EndFor
        \State \Return $L$
        \end{algorithmic}
    \end{algorithm}

    We now describe the details of the lazy interpretable sequence classification algorithm in Algorithm~\ref{alg:LISC}. To compute the distribution of $k$-mers across different classes in the training set $D$, it is necessary to traverse each sequence and its label (line 4). By using sliding windows of lengths ranging from 1 to $u$, all $k$-mers with length not exceeding $u$ are generated from each sequence (line 5). More precisely, a sliding window of length $k$ can generate $l-k+1$ $k$-mers from a sequence $seq_{train}$ of length $l$. Therefore, a single sequence $seq_{train}$ generates at most $\sum_{i=1}^{u} (l-i+1)$ $k$-mers before deduplication. Here, \texttt{generateKmers} returns only unique $k$-mers extracted from the sequence $seq_{train}$, i.e., if the same $k$-mer appears multiple times at different positions within the same sequence, it is counted only once. This deduplication ensures that the frequency recorded in the hash table $DHT$ reflects the number of sequences containing a given $k$-mer, rather than the total number of occurrences of the $k$-mer across all positions, which is consistent with the definitions of precision and recall in Equations~\eqref{eq:precision} and~\eqref{eq:recall} (lines 6 to 7).

    When multiple rules in $R_s$ share the same highest score, a tie-breaking strategy is applied: the label with the highest frequency among all highest scoring rules is selected, and the first rule encountered during the iteration with that label is chosen as the winner. If multiple labels share the same highest frequency, the first rule encountered during the iteration regardless of label is chosen as the winner. In practice, while ties are common, the majority of tied rules tend to share the same label, and cases where tied rules have different labels are rare.

    Next, we aim to find the best-matching rule for each sequence in test set \( T \). A rule consists of a subsequence used for classification and its corresponding class label. For a sequence \( seq_{test} \) in $T$, all \( k \)-mers with length not exceeding \( u \) are generated using the same method described above (line 9). After removing duplicates from the \( k \)-mers generated from \( seq_{test} \), they are combined with the class label set \( C \) to form a candidate rule set \( R_s \) for \( seq_{test} \) (line 10). The discriminative ability of a rule $r=(s[p,q],c)$ in \( R_s \) is evaluated using the following scoring function (lines 11 to 12):
    \begin{equation}
        \label{eq:function}
        f(r,D) = \alpha \cdot \text{precision}(r,D) + (1 - \alpha) \cdot \text{recall}(r,D),
    \end{equation}
    where $\text{precision}(r, D)$ is the ratio between the number of sequences in class $c$ that satisfy $r$ and the number of sequences in all classes that satisfy $r$, $\text{recall}(r, D)$ is the ratio between the number of sequences in class $c$ that satisfy $r$ and the number of all sequences in class $c$, and $\alpha \in (0, 1]$ is a weighting factor that determines the relative importance of precision and recall in the score function. More precisely, 

    \begin{equation}
        \label{eq:precision}
        \text{precision}(r, D) = \frac{\left| \left\{ (s_i, y_i) \mid y_i = c, s[p,q] \subseteq s_i \right\} \right|}{\left| \left\{ (s_i, y_i) \mid s[p,q] \subseteq s_i \right\} \right|},
    \end{equation}

    \begin{equation}
        \label{eq:recall}
        \text{recall}(r, D) = \frac{\left| \left\{ (s_i, y_i) \mid y_i = c, s[p,q]\subseteq s_i \right\} \right|}{\left| \left\{ (s_i, y_i) \mid y_i = c \right\} \right|}.
    \end{equation}
    
    The rule with the highest score in $R_s$ is identified as the optimal local rule for $seq_{test}$, and its class label is assigned to $seq_{test}$ (lines 14 to 16). When the $k$-mer contained in a rule appears in $seq_{test}$, the rule is considered to match $seq_{test}$, and such a match is required to be ungapped.
    
    It is worth noting that, in some cases, we are unable to find the best-matching rule for some test sequences. This is because a test sequence may not contain key subsequences, or its key subsequences do not appear in $D$. To address this issue, all local optimal rules discovered from $T$ are added to the rule set $R$. For a test sequence without a local optimal rule, the longest common subsequence (LCS) between the $k$-mer in each rule from $R$ and the sequence is computed (line 19). The new score is penalized by a factor proportional to the length of LCS (line 20).

    Unlike the primary classification path where the explanation is always an exact ungapped subsequence match, the explanation in the fallback case is based on LCS distance and should be interpreted as an approximate match. This fallback mechanism is transductive in nature, as it leverages rules collected from other test sequences. As demonstrated in Section~\ref{sec:lcs_tie}, it is triggered in only a negligible fraction of cases in practice.

    The time complexity of our algorithm is discussed as follows. Assuming the average sequence length is $l$, for a sequence, the number of $k$-mers generated with length not exceeding $u$ is
    $\sum_{i=1}^{u} (l - i + 1)$. Since $u \ll l$, this can be approximated as $u \times l$. In the pre-computing stage, our algorithm approximately generates $u \times l$ $k$-mers for each training sequence and records the frequency of each $k$-mer across different classes in the hash table $DHT$. The time complexity of this process is $O(|D| \times u \times l)$, where $|D|$ is the size of the training set. In the testing phase, each test sequence approximately generates $u \times l$ $k$-mers. Based on these $k$-mers and the label set $C$, it generates a rule set $R_s$ for each test sequence, which has a size of $u \times l \times |C|$, where $|C|$ is the size of the label set. The time complexity for calculating the score of each rule in $R_s$ is $O(u \times l \times |C|)$. Therefore, the total time complexity for processing all test sequences is $O(|T| \times u \times l \times |C|)$, where $|T|$ is the size of the test set. Then we calculate the LCS between the $k$-mer of each rule in $R$ and the sequences in $T^{\prime}$, where $T^{\prime}$ is the set of sequences in $T$ without the local optimal rule. The time complexity for calculating the LCS is $O(u \times l)$, and selecting the best rule takes $O(|R|)$. Therefore, the time complexity for processing the sequences without the local optimal rule is $O(|T^{\prime}| \times |R| \times u \times l)$. Since $|T^{\prime}| \leq |T|$ and $|R| \leq |T|$, the time complexity is at most $O(|T|^2 \times u \times l)$.
    
    Considering all the components, the total time complexity of our algorithm is at most:
    
    \[
    O(u \times l \times (|D| + |T| \times |C| + |T|^2)).
    \]
    
    The dominant terms in the time complexity are linear with respect to both the training set size and the test set size, corresponding to the pre-computing and primary prediction stages, respectively. The quadratic term introduced by the longest common subsequence based fallback mechanism, while theoretically present, is triggered in only a small fraction of test sequences across all data sets, as demonstrated in Section~\ref{sec:lcs_tie}, and thus its practical contribution to the overall computational cost is relatively limited. In most cases, the running time of our algorithm is primarily determined by the linear terms.

\subsection{Theoretical analysis}
    In this section, we provide a theoretical analysis to show why our algorithm can achieve good generalization capability. That is, when the score of best matching rule in terms of Equation~\eqref{eq:function} is large enough, the probability of assigning the unlabeled sequence to a randomly chosen class is quite low.
    \begin{assumption}
    \label{as:1}
    The unlabeled test sequence does not belong to the target class $c$.
    \end{assumption}
    \begin{assumption}
    \label{as:2}
    Under Assumption~\ref{as:1}, it is reasonable to assume that each $k$-mer derived from the unlabeled test sequence can match each training sequence in class $c$ with the same probability $p$.
    \end{assumption}
    \begin{assumption}
    \label{as:3}
    The matching probability $p$ between the unlabeled test sequence and training sequences in class $c$ is extremely low under Assumption~\ref{as:1}.
    \end{assumption}
    \begin{theorem}
    \label{th:1}
    Under Assumption \ref{as:1}, \ref{as:2}, and \ref{as:3}, given a $k$-mer that is a subsequence of an unlabeled test sequence, the probability of its matching score in terms of Equation~\eqref{eq:function} exceeding \(t\) is at most \( e^{-2n_c \left( \frac{t - \alpha}{1 - \alpha} - p \right)^2} \), where \(n_c\) is the number of sequences in class \(c\) and \(\alpha\) is the weighting parameter.
    \end{theorem}
    \begin{proof}
    Let \(X_1, \dots, X_{n_c}\) be independent Bernoulli random variables, where \(X_i = 1\) indicates that the \(i\)-th sequence in class $c$ matches the \(k\)-mer, and \(X_i = 0\) indicates that it does not. Similarly, for the same \(k\)-mer, it is matched with \(m_o\) sequences in other classes. Let \(Y_1, \dots, Y_{m_o}\) be independent Bernoulli random variables, where \(Y_j = 1\) indicates that the \(j\)-th sequence matches the \(k\)-mer, and \(Y_j = 0\) indicates that it does not.
    
    To evaluate the discriminative ability of the \(k\)-mer, we combine $k$-mer with class $c$ to form a rule $r$ and then calculate the score for $r$ according to Equation~\eqref{eq:function} . Expanding precision$(r,D)$ and recall$(r,D)$ gives:
    \begin{equation}
    \label{eq:f-TP}
    f(r,D) = \alpha \cdot \frac{TP}{TP + FP} + (1 - \alpha) \cdot \frac{TP}{TP + FN}.
    \end{equation}
    \par
    Since \(TP = \sum\limits_{i=1}^{n_c} X_i =X \), \(FP = \sum\limits_{j=1}^{m_o} Y_j = Y\), and \(TP + FN = n_c\), Equation~\eqref{eq:f-TP} can be reformulated as follows:
    \begin{equation}
    f(r,D) = \alpha \cdot \frac{X}{X + Y} + (1 - \alpha) \cdot \frac{X}{n_c}.
    \end{equation}
    \par
    Since \(\frac{X}{X + Y} \leq 1\), it follows that:
    \begin{equation}
    \label{in:f-X}
    f(r,D) \leq \alpha + (1 - \alpha) \cdot \frac{X}{n_c}.
    \end{equation}
    \par
    To show that \(\Pr(f(r,D) \geq t)\) is small, according to Inequality~\eqref{in:f-X}, this is equivalent to showing that:
    \begin{align}
        \Pr(f(r,D) \geq t) &\leq \Pr\left( \alpha + (1 - \alpha) \cdot \frac{X}{n_c} \geq t \right) \\
        &= \Pr\left( \frac{X}{n_c} \geq \frac{t - \alpha}{1 - \alpha} \right).
        \label{in:pr}
    \end{align}

    \par
    According to the Hoeffding's inequality~\cite{bentkus2004hoeffding}:
    \begin{equation}
    \label{in:HF}
    \Pr\left( \frac{1}{n_c} \sum_{i=1}^{n_c} X_i - \mu  \geq \epsilon \right) \leq e^{-\frac{2n_c\epsilon^2}{(b - a)^2}},
    \end{equation}
    where each \( X_i \in [a, b] \) and \( \mu =E[X_i] \).
    
    In the case of a Bernoulli random variable \( X_i \in \{0, 1\} \), we have \(a=0\), \(b=1\), and \( E[X_i] = p \), and Inequality~\eqref{in:HF} becomes:
    
    \begin{equation}
    \label{in:BHF}
    \Pr\left( \frac{1}{n_c} \sum_{i=1}^{n_c} X_i - p \geq \epsilon \right) \leq e^{-2n_c\epsilon^2}.
    \end{equation}
    \par
    By combining Inequality~\eqref{in:pr} and Inequality~\eqref{in:BHF}, \(\epsilon\) can be expressed as:
    \begin{equation}
        \epsilon = \frac{t - \alpha}{1 - \alpha} - p.
    \end{equation}
    \par
    When \( t \) is close to 1, approximately we have \( \epsilon = 1 - p \). Assuming \( p = 0.2 \) and \( n_c = 50 \), \(\Pr(f(r,D) \geq t) \leq e^{-2n_c\epsilon^2} \) is approximately \( 1.60 \times 10^{-28} \), indicating a very low probability.
    \end{proof}
\section{Experiment}
\label{sect:e}
    We conducted comprehensive experiments on 14 real-world data sets to evaluate the performance of our algorithm. Specifically, our goal is to address the following research questions (RQs):  
    \begin{itemize}
        \item \textbf{RQ1}: Can our method outperform the state-of-the-art interpretable sequence classification methods in terms of predictive performance?  
        \item \textbf{RQ2}: Can our method provide more intuitive explanations for classification results than existing methods?
        \item \textbf{RQ3}: Is our algorithm faster than existing methods?  
        \item \textbf{RQ4}: Is our algorithm robust to its parameters?
    \end{itemize}

    \subsection{Experimental setup}
        \subsubsection{Data sets}
            Fourteen real-world data sets are utilized to evaluate the performance of our algorithm: Activity \cite{asuncion2007uci}, Aslbu \cite{fradkin2015mining}, Auslan2 \cite{fradkin2015mining}, Context \cite{mantyjarvi2004sensor}, Epitope \cite{deng2009contrasting}, Gene \cite{wei2013improved}, News \cite{7360207}, Pioneer \cite{fradkin2015mining}, Question \cite{https://doi.org/10.1002/sam.11192}, Robot \cite{7360207}, Reuters \cite{7360207}, Skating \cite{fradkin2015mining}, Unix \cite{7360207}, and Webkb \cite{7360207}. The details of these data sets are summarized in Table~\ref{tab:dataset}, where $|D|$ represents the number of sequences, $|E|$ is the size of the alphabet, $\text{min}l$ and $\text{max}l$ are the minimum and maximum sequence lengths, and $|C|$ indicates the number of classes.

            In all data sets, each item is defined as a discrete symbol. The concrete meaning of an item varies across different types of data sets: for text data sets (Question, Reuters, News, and Webkb), each item corresponds to a word obtained by splitting the raw text on whitespace and punctuation marks, followed by stemming to reduce each word to its root form; for biological sequence data sets (Gene and Epitope), each item corresponds to a single character such as a nucleotide or amino acid letter; for data sets derived from numerical time series (Auslan2, Context, Pioneer, and Skating), the numerical values were first discretized into symbolic states using either the Persist algorithm~\cite{morchen2005optimizing} or manually chosen thresholds, and the resulting symbolic interval sequences were then converted to discrete sequences; for the remaining data sets, each item is inherently discrete, directly corresponds to a sensor reading or action label.

            \begin{table}[h]
                \centering
                \caption{Some characteristics of the benchmark data sets used in the experiments.}
                \setlength{\tabcolsep}{3.3mm}{
                \begin{tabular}{c|rrrrr}
                    \toprule
                        Data set & $|D|$ & $|E|$ & $\text{min}l$ & $\text{max}l$ & $|C|$ \\
                    \midrule
                        Activity & 35 & 10 & 12 & 43 & 2 \\
                        Aslbu & 424 & 250 & 2 & 54 & 7 \\
                        Auslan2 & 200 & 16 & 2 & 18 & 10 \\
                        Context & 240 & 94 & 22 & 246 & 5 \\
                        Epitope & 2392 & 20 & 9 & 21 & 2 \\
                        Gene & 2942 & 5 & 41 & 216 & 2 \\
                        News & 4976 & 27884 & 1 & 6779 & 5 \\
                        Pioneer & 160 & 178 & 4 & 100 & 3 \\
                        Question & 1731 & 3612 & 4 & 29 & 2 \\
                        Robot & 4302 & 95 & 24 & 24 & 2 \\
                        Reuters & 1010 & 6380 & 4 & 533 & 4 \\
                        Skating & 530 & 82 & 18 & 240 & 7 \\
                        Unix & 5472 & 1697 & 1 & 1400 & 4 \\
                        Webkb & 3667 & 7736 & 1 & 20628 & 3 \\
                    \bottomrule     
                \end{tabular}}
                \label{tab:dataset}
            \end{table}

        \subsubsection{Evaluation measures}
            To evaluate predictive performance, we use classification accuracy and Macro F1-score. Accuracy measures the overall proportion of correctly classified sequences. Macro F1-score is particularly suitable for data sets with class imbalance, as it gives equal weight to each class and therefore provides a more balanced assessment of class-wise performance.
            
            For interpretability, we primarily consider the average rule length (\textit{Len}$_{avg}$), since shorter rules are generally easier to understand and verify. We also report the model size ($\#Size$) as a supplementary interpretability metric. However, compared with \textit{Len}$_{avg}$, $\#Size$ is a less direct measure of interpretability in our setting, because lazy and eager methods generate explanations in fundamentally different ways.
            
            To improve the reliability of the results, each experiment is independently repeated five times with 5-fold cross-validation on each data set. Note that cross-validation is used only for performance evaluation rather than hyperparameter tuning. The source code and the data sets used in the experiments are publicly available at \url{https://github.com/li-pj/FINS}.

        \subsubsection{Baseline methods}
            The following baseline methods are included: CR2N \cite{collery2023neuralbased}, DISC \cite{shvo2021interpretable}, SeqDT \cite{9411677}, and RSForest \cite{HE2024120478}. The first three methods are state-of-the-art interpretable classifiers for sequences and the last method is one of the latest non-interpretable sequence classifiers in the literature. Note that non-interpretable classification methods such as RSForest usually can achieve better predictive performance than their interpretable counterparts.
            \par
            CR2N \cite{collery2023neuralbased} learns interpretable classification rules based on convolutional neural network. To adapt it to multi-class tasks, a one-vs-all strategy is employed. For both of its two variants, CR2N{\scriptsize (local)} and CR2N{\scriptsize (global)}, we use the following parameter setting: $lr = 0.1$, $epochs = 200$, and $\lambda = 10^{-5}$.
            \par
            DISC \cite{shvo2021interpretable} learns a finite automaton for sequence classification through discrete optimization and asserts that the method is interpretable. Its parameters are specified as $ q_{max} = 10 $ and $id = 1$.
            \par
            SeqDT \cite{9411677} is a tree-based sequence classifier that can inherently be considered interpretable due to its decision tree structure. Its default parameters are set as follows: $maxL = 4$, $g = 1$, $pru = \text{true}$, $\varepsilon = 0.1$, $minS = 0.0$, $minN = 2$, and $maxD = 0$.
            \par
            RSForest is an ensemble classifier based on random forests, which is typically considered to be a non-interpretable classification method due to the usage of multiple decision trees. Its default parameters are set as follows: $maxL = 4$, $g = 0$, $\epsilon = 0.1$, $q = 50$, $minNum = 2$, $p = 10$, and $c = 50\%$.
            \par 
            For our algorithm, the parameters are set as follows: the maximum number of subsequences $u = 4$, and the weighting parameter $\alpha = 0.9$. These parameter values were fixed across all data sets, with cross-validation used solely for performance evaluation and no test folds involved in parameter tuning. All experiments were performed on a server equipped with an Intel Xeon Platinum 8163 processor (2.50GHz, 48 cores) and 256 GB of memory.
    \subsection{Investigation of RQ1}
\begin{table}[h]
    \centering
    \caption{Performance comparison of different methods in terms of classification accuracy (\%). Values are reported as mean (standard deviation).}
    \setlength{\tabcolsep}{2.5mm}{
    \resizebox{\textwidth}{!}{%

    \begin{tabular}{l|ccccc|c}
        \toprule
        Data set & Ours & CR2N{\scriptsize (local)} & CR2N{\scriptsize (global)} & DISC & SeqDT & RSForest\\
        \midrule
        Activity   & 97.1(1.1) & 65.7(8.6) & 70.3(12.8) & 68.2(1.3) & \textbf{95.4}(5.3) & 99.1(1.8) \\
        Aslbu      & 48.1(0.8) & 26.5(1.7) & 28.7(1.2) & 48.2(0.3) & \textbf{55.9}(2.7) & 60.9(1.3) \\
        Auslan2    & \textbf{28.0}(1.3) & 12.9(5.8) & 14.0(4.2) & 18.2(0.9) & 27.5(1.4) & 29.6(1.5) \\
        Context    & 80.8(1.1) & 21.1(6.1) & 20.8(5.5) & 35.1(0.4) & \textbf{84.6}(1.4) & 90.4(0.6) \\
        Epitope    & \textbf{93.1}(0.3) & 54.8(4.7) & 58.4(5.5) & 56.0(0.8) & 83.9(0.3) & 93.5(0.4) \\
        Gene       & \textbf{100.0}(0.0) & 84.2(13.2) & 78.6(9.3) & 71.6(1.2) & \textbf{100.0}(0.0) & 100.0(0.0) \\
        News       & \textbf{96.8}(0.1) & 20.0(0.7)    & 20.1(1.2)    & 82.7(0.1) & 89.2(0.2) & 95.5(0.2) \\
        Pioneer    & 99.4(0.0) & 55.5(8.9) & 46.7(6.4) & 61.2(1.6) & \textbf{98.9}(1.4) & 100.0(0.3) \\
        Question   & \textbf{97.0}(0.1) & 75.4(4.6) & 74.3(4.2) & 81.6(0.0) & 93.5(0.1) & 93.3(0.3) \\
        Reuters    & \textbf{92.5}(0.6) & 29.2(2.3) & 28.5(3.1) & 63.4(1.3) & 89.7(0.6) & 95.1(0.2) \\
        Robot      & 92.3(0.1) & \textbf{93.9}(1.5) & 72.6(5.1) & 60.4(0.9) & 88.4(0.4) & 93.0(0.2) \\
        Skating    & 24.7(0.7) & 16.8(4.9) & 15.7(6.2) & 22.6(0.7) & \textbf{27.4}(1.3) & 27.4(2.0) \\
        Unix       & \textbf{92.4}(0.1) & 47.1(7.6) & 47.0(6.2) & 66.2(1.2) & 90.6(0.5) & 91.6(0.1) \\
        Webkb      & 85.7(0.3) & 35.7(5.1)    & 43.8(4.9)    & 70.1(0.3) & \textbf{88.8}(0.2) & 91.2(0.2) \\
        \midrule
        Avg.       & \textbf{80.6} & 45.5 & 45.7 & 57.5 & 79.6 & 82.9  \\
        \bottomrule     
    \end{tabular}
    }
    }
    \label{tab:acc}
\end{table}

\begin{table}[h]
    \centering
    \caption{Performance comparison of different methods in terms of Macro F1-score (\%). Values are reported as mean (standard deviation).}
    \setlength{\tabcolsep}{2.5mm}{
    \resizebox{\textwidth}{!}{%
    \begin{tabular}{l|ccccc|c}
        \toprule
        Data set & Ours & CR2N{\scriptsize (local)} & CR2N{\scriptsize (global)} & DISC & SeqDT & RSForest\\
        \midrule
        Activity   & 96.9(1.2) & 55.2(12.2) & 53.9(14.4) & 68.6(0.9) & \textbf{94.8}(5.9) & 99.2(2.2) \\
        Aslbu      & 34.3(1.0) & 8.1(0.8)  & 8.9(1.1)  & \textbf{44.3}(0.2) & 37.9(2.5) & 35.8(1.3) \\
        Auslan2    & 21.0(0.9) & 2.7(0.0)  & 3.1(0.0)  & 14.9(0.0) & \textbf{26.6}(1.0) & 18.8(1.7) \\
        Context    & 80.6(1.0) & 6.9(0.0)  & 6.5(0.0)  & 34.1(0.0) & \textbf{84.9}(1.5) & 91.2(0.6) \\
        Epitope    & \textbf{93.0}(0.3) & 51.5(7.3) & 51.7(8.4) & 57.6(0.6) & 83.0(0.3) & 93.7(0.5) \\
        Gene       & \textbf{100.0}(0.0) & 78.8(17.9) & 70.9(12.9) & 72.0(1.5) & \textbf{100.0}(0.0) & 100.0(0.0) \\
        News       & \textbf{96.8}(0.1) & 7.0(0.4)   & 7.4(1.7)    & 72.0(0.1) & 89.2(2.1) & 95.5(0.2) \\
        Pioneer    & 99.4(0.2) & 40.9(8.7) & 35.1(6.3) & 64.4(0.1) & \textbf{98.9}(1.4) & 99.7(0.4) \\
        Question   & \textbf{97.0}(0.1) & 64.7(7.1) & 70.4(6.0) & 83.5(0.0) & 93.5(0.1) & 93.2(0.3) \\
        Reuters    & \textbf{92.4}(0.6) & 16.8(2.6) & 14.7(3.4) & 68.2(1.5) & 89.6(0.6) & 94.8(0.2) \\
        Robot      & 92.3(0.1) & \textbf{93.3}(1.5)& 68.9(8.2) & 65.4(1.2) & 88.4(0.4) & 92.8(0.2) \\
        Skating    & 23.4(0.7) & 4.1(0.0)  & 3.8(0.0)  & 22.1(0.2)  & \textbf{30.2}(1.3) & 26.5(1.8) \\
        Unix       & \textbf{90.7}(0.1) & 31.1(5.7) & 28.2(5.6) & 69.5(2.3) & 87.0(0.5) & 89.5(0.1) \\
        Webkb      & 85.8(0.3) & 22.4(0.9)    & 26.7(6.5)    & 72.9(0.5) & \textbf{88.1}(0.2) & 90.9(0.2) \\
        \midrule
        Avg.       & \textbf{78.8} & 34.5 & 32.2 & 57.8 & 78.1 & 80.8\\
        \bottomrule     
    \end{tabular}
    }
    }
    \label{tab:f1}
\end{table}

Table~\ref{tab:acc} and Table~\ref{tab:f1} present the predictive performance of the baseline methods and our algorithm in terms of classification accuracy and Macro F1-score, respectively. Based on Tables~\ref{tab:acc} and~\ref{tab:f1}, several observations can be made.
\par
Our algorithm shows competitive performance among the interpretable methods across multiple data sets. In particular, compared with the rule-based methods CR2N and DISC, it generally achieves better results on many data sets in terms of accuracy and Macro F1-score. This suggests that the proposed method is competitive not only in terms of overall accuracy but also under a class-balanced evaluation metric. Although SeqDT can obtain comparable predictive performance on some data sets, its explanations are generally less concise, as discussed in Section~\ref{sect:RQ2}.
\par
It is worth noting that CR2N does not natively support multiclass classification. In our experiments, we extend it using a one-vs-all voting strategy, which may partly affect its performance on multiclass data sets. However, except for Robot, CR2N also does not show particularly good results on binary data sets, suggesting that its weaker performance cannot be explained solely by this extension.
\par
The results in terms of Macro F1-score are broadly consistent with those in terms of accuracy. Since Macro F1-score is more sensitive to class imbalance, this observation suggests that the performance of our algorithm is not mainly limited to majority classes. Instead, it appears to maintain relatively stable performance across different classes on many data sets.
\par
Compared with the non-interpretable baseline RSForest, our algorithm remains competitive overall, although a performance gap can still be observed on some data sets. This observation is consistent with the common trade-off between interpretability and predictive performance. RSForest benefits from ensemble learning but lacks transparency, whereas our method focuses on interpretable, instance-specific explanations. Overall, the results suggest that the proposed method provides a reasonable balance between predictive performance and interpretability.
\begin{figure}[tbp]
    \centering
    \begin{subfigure}[b]{0.48\textwidth}
        \includegraphics[trim=3cm 0.5cm 2cm 0cm, clip, width=\textwidth]{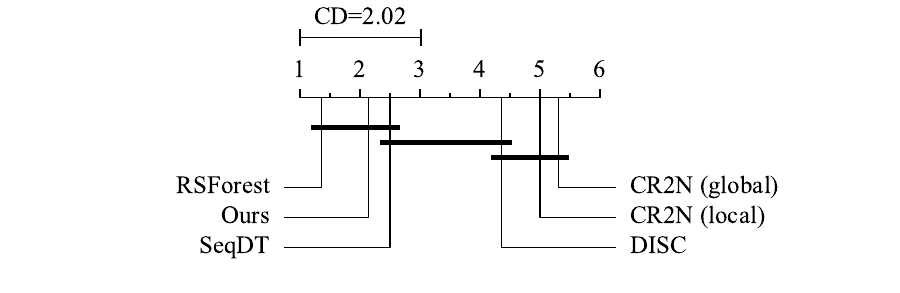}
        \caption{Classification Accuracy}
        \label{fig:cd_acc}
    \end{subfigure}
    \hfill
    \begin{subfigure}[b]{0.48\textwidth}
        \includegraphics[trim=3cm 0.5cm 2cm 0cm, clip,width=\textwidth]{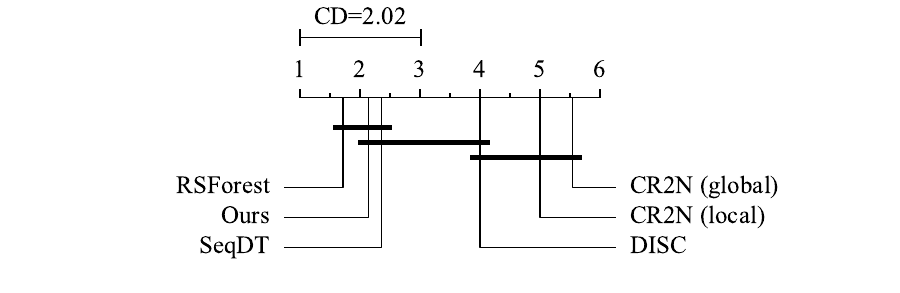}
        \caption{Macro F1-score}
        \label{fig:cd_f1}
    \end{subfigure}
    \caption{CD diagrams of the compared methods in terms of (a) classification accuracy and (b) Macro F1-score. The critical difference was computed using the Nemenyi post-hoc procedure at $\alpha=0.05$, yielding the same CD value of 2.02 for both metrics. If two methods are connected by a horizontal bar, then their performance gap is not statistically significant.}

    \label{fig:cd}
\end{figure}

To further assess the statistical significance of the observed performance differences, Figure~\ref{fig:cd} presents the CD diagrams based on the average ranks of the compared methods across data sets. The critical difference was computed using the Nemenyi post-hoc procedure at $\alpha=0.05$, yielding the same CD value of 2.02 for both classification accuracy and Macro F1-score. In the diagrams, methods connected by a horizontal bar are not statistically significantly different from each other with respect to their classification performance.

As shown in Figure~\ref{fig:cd}, our method achieves a better average rank than both CR2N(local) and CR2N(global) in terms of both evaluation metrics, and the corresponding rank differences exceed the critical difference. In contrast, our method is connected with RSForest and SeqDT, indicating that the performance differences between them are not statistically significant. Overall, these results provide further statistical evidence that the proposed method significantly outperforms the two CR2N variants while maintaining predictive performance comparable to the strongest competing methods. Moreover, among the interpretable baselines considered in this study, our method exhibits the best overall performance.

    \subsection{Investigation of RQ2}
    \label{sect:RQ2}

\begin{table}[h]
    \centering
    \caption{Interpretability comparison of different methods in terms of $Len_{avg}$. Values are reported as mean (standard deviation).}
    \setlength{\tabcolsep}{2mm}{
    \begin{tabular}{l|cccc}
        \toprule
        Data set & Ours & CR2N{\scriptsize (local)} & CR2N{\scriptsize (global)} &  SeqDT \\
        \midrule
        Activity & 2.0(0.1) & 2.7(0.4) & 5.1(1.5) & \textbf{1.1}(0.1) \\
        Aslbu & \textbf{2.0}(0.0) & 9.2(0.9) & 9.7(1.1) & 8.4(0.3) \\
        Auslan2 & \textbf{2.6}(0.1) & 16.8(0.0) & 19.1(0.0) & 4.6(0.2) \\
        Context & \textbf{2.7}(0.0) & 11.8(0.0) & 12.0(0.0) & 3.7(0.2) \\
        Epitope & \textbf{3.1}(0.0) & 3.5(0.6) & 4.5(0.4) & 13.6(0.7) \\
        Gene & \textbf{1.0}(0.0) & 2.6(1.0) & 3.1(1.0) & \textbf{1.0}(0.0) \\
        News & \textbf{1.4}(0.1) & 2.7(1.3) & 3.7(2.3) & 35.9(0.5) \\
        Pioneer & \textbf{1.2}(0.0) & 9.6(1.9) & 7.3(1.0) & 2.3(0.1) \\
        Question & \textbf{1.4}(0.0) & 7.8(1.7) & 7.3(1.0) & 9.1(0.1) \\
        Reuters & \textbf{1.7}(0.0) & 7.2(2.2) & 8.2(1.1) & 7.2(0.1) \\
        Robot & \textbf{2.9}(0.0) & 6.1(0.4) & 6.6(0.4) & 12.1(0.4) \\
        Skating & \textbf{3.1}(0.1) & 12.9(0.0) & 15.8(0.0) & 16.3(1.1) \\
        Unix & \textbf{2.3}(0.0) & 10.2(2.8) & 7.4(2.1) & 15.4(0.5) \\
        Webkb & \textbf{2.1}(0.0) & 2.2(1.2) & 7.4(0.8) & 10.2(0.2) \\
        \midrule
        Avg. & \textbf{2.1} & 7.5 & 8.4 & 10.1 \\
        \bottomrule     
    \end{tabular}
    }
    \label{tab:len}
\end{table}

\begin{table}[h]
    \centering
    \caption{Interpretability comparison of different methods in terms of $\#Size$. Values are reported as mean (standard deviation).}
    \setlength{\tabcolsep}{2mm}{
    \begin{tabular}{l|cccc}
        \toprule
        Data set & Ours & CR2N{\scriptsize (local)} & CR2N{\scriptsize (global)} & SeqDT \\
        \midrule
        Activity & 3.0(0.2) & 24.0(4.7) & 2.9(0.8) & \textbf{2.2}(0.1) \\
        Aslbu & 75.0(1.5) & 63.9(8.7) & \textbf{6.2}(0.7) & 43.8(1.2) \\
        Auslan2 & 15.8(0.6) & 42.8(0.0) & \textbf{12.3}(0.0) & 15.0(1.1) \\
        Context & 28.0(0.2) & 346.8(0.0) & \textbf{7.4}(0.0) & 10.0(0.7) \\
        Epitope & 268.4(3.3) & 7.3(1.1) & \textbf{2.0}(0.3) & 106.6(1.3) \\
        Gene & \textbf{2.0}(0.0) & 169.9(20.8) & 2.4(0.5) & \textbf{2.0}(0.0) \\
        News & 226.2(1.5) & 3384.3(35.6) & \textbf{2.4}(1.1) & 147.0(1.1) \\
        Pioneer & 6.2(0.2) & 139.6(14.3) & 4.4(0.5) & \textbf{4.0}(0.1) \\
        Question & 103.0(0.5) & 40.2(2.0) & \textbf{3.8}(0.4) & 31.8(0.5) \\
        Reuters & 85.4(1.2) & 641.0(98.0) & \textbf{5.0}(0.7) & 23.4(0.7) \\
        Robot & 385.2(3.2) & 8.2(1.0) & \textbf{2.6}(0.4) & 113.0(3.0) \\
        Skating & 92.2(1.0) & 374.1(0.0) & \textbf{9.1}(0.0) & 96.4(1.8) \\
        Unix & 240.4(1.7) & 2022.8(252.4) & \textbf{5.3}(1.3) & 90.2(1.2) \\
        Webkb & 350.0(3.6) & 10316.5(91.1) & \textbf{5.1}(0.7) & 77.6(1.4) \\
        \midrule
        Avg. & 134.0 & 1184.0 & \textbf{5.6} & 54.5 \\
        \bottomrule     
    \end{tabular}
    }
    \label{tab:size}
\end{table}

    The interpretability of rule-based models mainly lies in the length of the rules, as shorter rules are generally easier to understand. Although the size of the rule set is also a relevant factor, our algorithm adopts a lazy learning strategy and generates the best-matching rule for each test sequence. As a result, it tends to produce a more complete set of instance-specific rules, making direct comparison of rule set size with eager methods less straightforward. In tree-based models, each path from the root to a leaf can be viewed as a decision rule. Accordingly, we calculate the length of each rule in SeqDT by counting the number of nodes along each root-to-leaf path.
    \par
    Table~\ref{tab:len} compares the interpretability of different methods in terms of average rule length. Overall, the rules generated by our algorithm are shorter than those of CR2N and SeqDT on most data sets. In particular, our method achieves the smallest average rule length on nearly all data sets, with an overall average of 2.1, compared with 10.1 for SeqDT. These results suggest that the explanations produced by our method are generally more concise.
    \par
    This advantage is closely related to the form of the explanation. The rule generated by our algorithm consists of a single short ungapped subsequence, which directly supports the predicted label and is easy to inspect. In contrast, CR2N typically produces rules involving multiple conditions connected by logical operators, while SeqDT explains predictions through conjunctions of subsequence-based tests along decision paths. Such forms are usually more complex and may impose a higher cognitive burden on users.
    \par
    Table~\ref{tab:size} further reports the model size of different methods. However, this measure should be interpreted with caution. Eager methods aim to construct a compact global model during training, whereas our method focuses on generating local explanations for individual test sequences. Therefore, a larger size in our method does not necessarily imply lower interpretability in the same sense as in eager models. Instead, it mainly reflects the greater diversity of instance-specific explanations produced by the lazy learning strategy.
    \par
    Overall, the results in Tables~\ref{tab:len} and~\ref{tab:size} suggest that our method provides shorter and more intuitive explanations than the compared interpretable baselines, thereby giving a positive answer to RQ2.

    \subsection{Investigation of RQ3}

    \begin{figure}[!ht]
        \centering
        \includegraphics[width=0.98\textwidth]{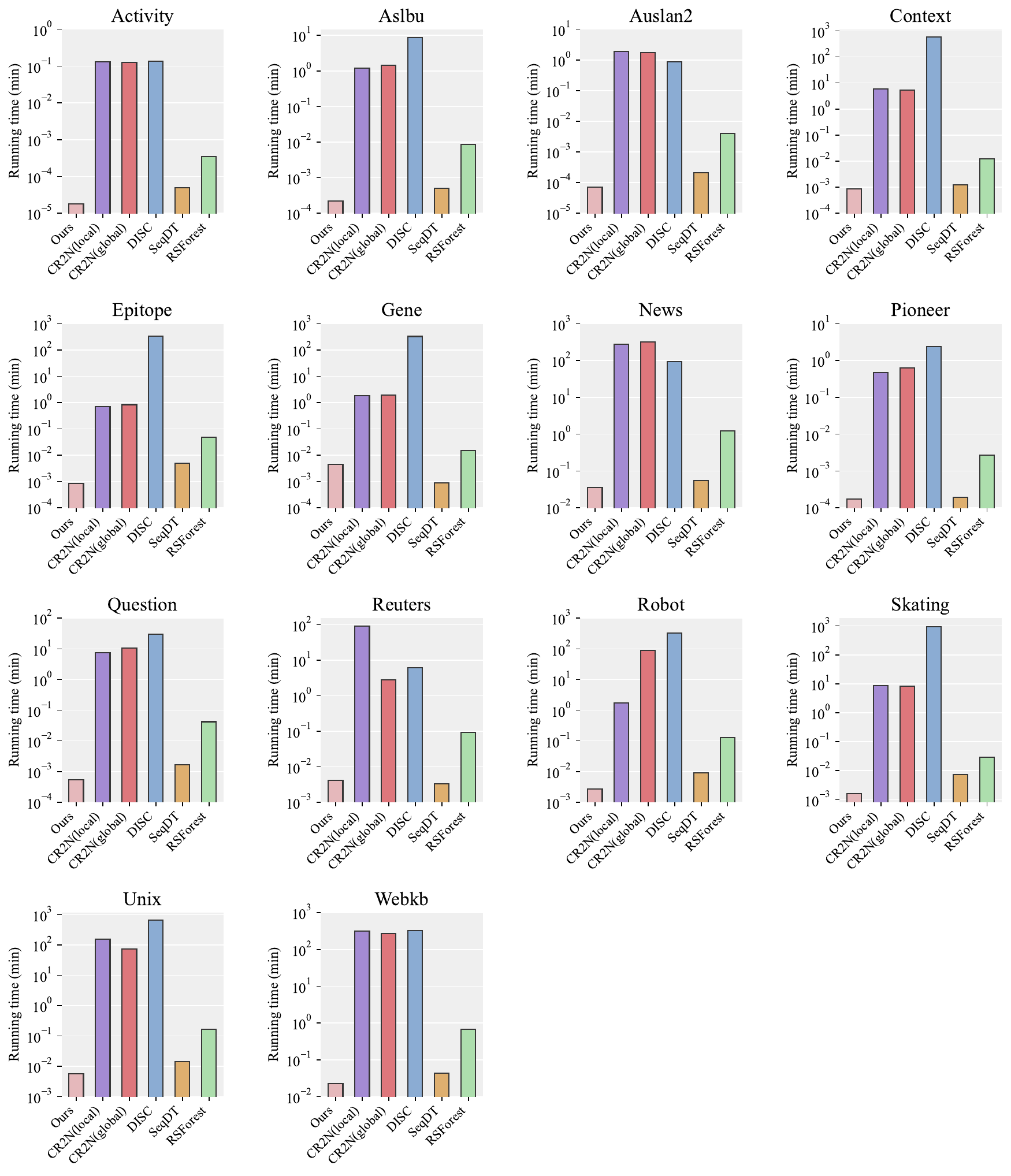}
        \caption{The running time comparison among different methods.} \label{fig:time}
    \end{figure}

    We compared the running time of different methods, as shown in Figure~\ref{fig:time}. Overall, our algorithm is substantially faster than CR2N and DISC on most data sets, and is also faster than SeqDT in the majority of cases. Compared with RSForest, our method remains competitive in efficiency and shows noticeable advantages on several data sets, although the gap is less consistent than that observed for CR2N and DISC.
    \par
    The efficiency of our method mainly comes from its semi-lazy design. Instead of constructing a global classifier through a time-consuming training process, it precomputes subsequence statistics from the training set and stores them in a hash table, so that prediction only requires efficient lookup and scoring for each test sequence.
    \par
    By contrast, CR2N requires iterative neural network training in multiclass tasks, which leads to high computational cost. DISC is based on discrete optimization, and its DFA learning procedure relies on solving mixed integer optimization problems, which is also time-consuming. SeqDT builds a decision tree by recursively searching for the best subsequence-based split at each node, so the repeated split selection process increases the overall training cost. RSForest further amplifies this cost by constructing an ensemble of such trees on different sampled subsequence sets. Therefore, although the relative advantage of our method varies across baselines and data sets, it generally provides favorable running efficiency for sequence classification tasks.

    \subsection{Investigation of RQ4}

\begin{figure}[t]
            \centering
            \includegraphics[width=\textwidth]{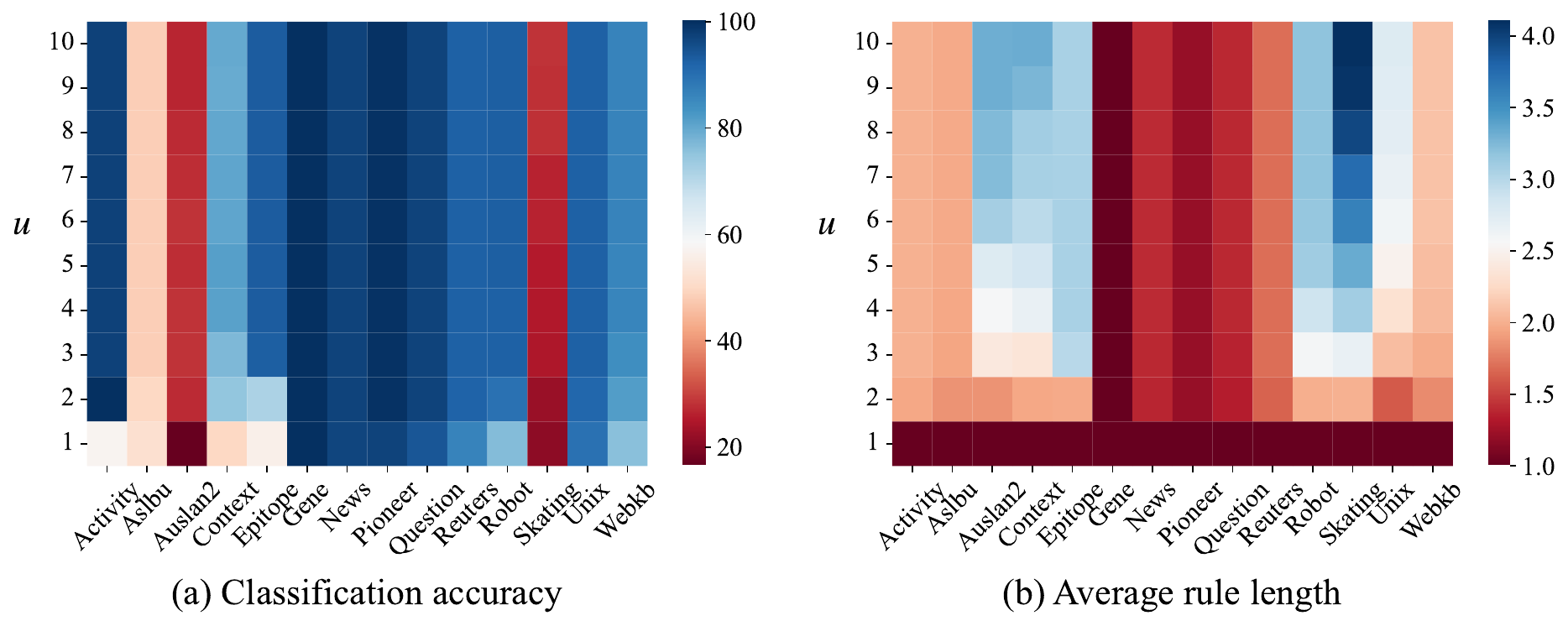}
            \caption{Impact of varying $u$ on classification accuracy and average rule length.} \label{fig:u}
        \end{figure}

        Figure~\ref{fig:u} illustrates the impact of the maximum subsequence length \( u \) on classification accuracy and average rule length. In this case, the parameter \( \alpha = 0.9\) is fixed.
        \begin{itemize}
            \item Classification Accuracy: When \( u \geq 4 \), the accuracy of most data sets remains stable within a high range, indicating that further increasing \( u \) has only a minimal effect on accuracy once \( u \) reaches 4. Choosing an appropriate value for \( u \) effectively reduces the space required to store all subsequences of the training set, improving efficiency.
            \item Average Rule Length: As \( u \) increases, the average rule length for some data sets gradually increases. However, for most data sets, the rule length stabilizes when \( u > 1 \). Notably, even when \( u \) reaches 10, the average rule length for all data sets remains at most around 4. This further confirms that our method achieves good classification performance with concise rules.
        \end{itemize}

        \begin{figure}[t]
            \centering
            \includegraphics[width=\textwidth]{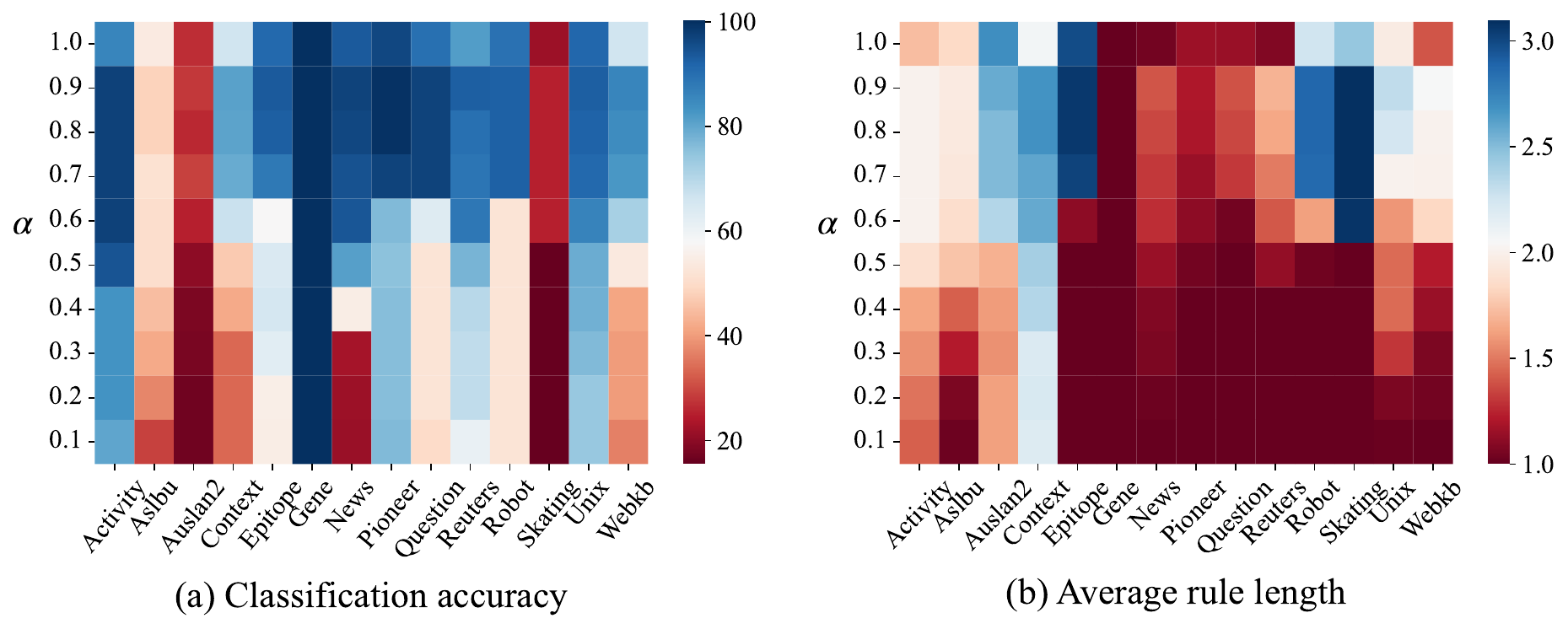}
            \caption{Impact of varying $\alpha$ on classification accuracy and average rule length.} \label{fig:alpha}
        \end{figure}
        Figure~\ref{fig:alpha} illustrates the impact of the weighting parameter \( \alpha \) on classification accuracy and average rule length. In this case, the parameter \( u = 4\) is fixed.
        \begin{itemize}
            \item Classification Accuracy: As \(\alpha\) increases, the model's accuracy gradually improves. It is noteworthy that when \(\alpha = 1.0\), where the scoring function of the rule only considers precision, the accuracy of the model decreases. This indicates that the scoring function, which is a linear combination of precision and recall, is crucial for evaluating the discriminative ability of a rule.
            \item Average Rule Length: As $\alpha$ increases, the average rule length also gradually increases. Combining this with the change in accuracy, it is evident that relatively longer rules have stronger discriminative ability. Meanwhile, we did not include a penalty term for rule length in the scoring function, as the parameter $u$ has already been set to a small value.
        \end{itemize}
        \par

        In summary, our algorithm can achieve better running efficiency and enhanced predictive ability by flexibly adjusting the parameters $u$ and $\alpha$.

        \subsection{Further Analysis}
        \subsubsection{Rule Utilization and Tie-Breaking}
        \label{sec:lcs_tie}

\begin{figure}[t]
            \centering
            \includegraphics[width=\textwidth]{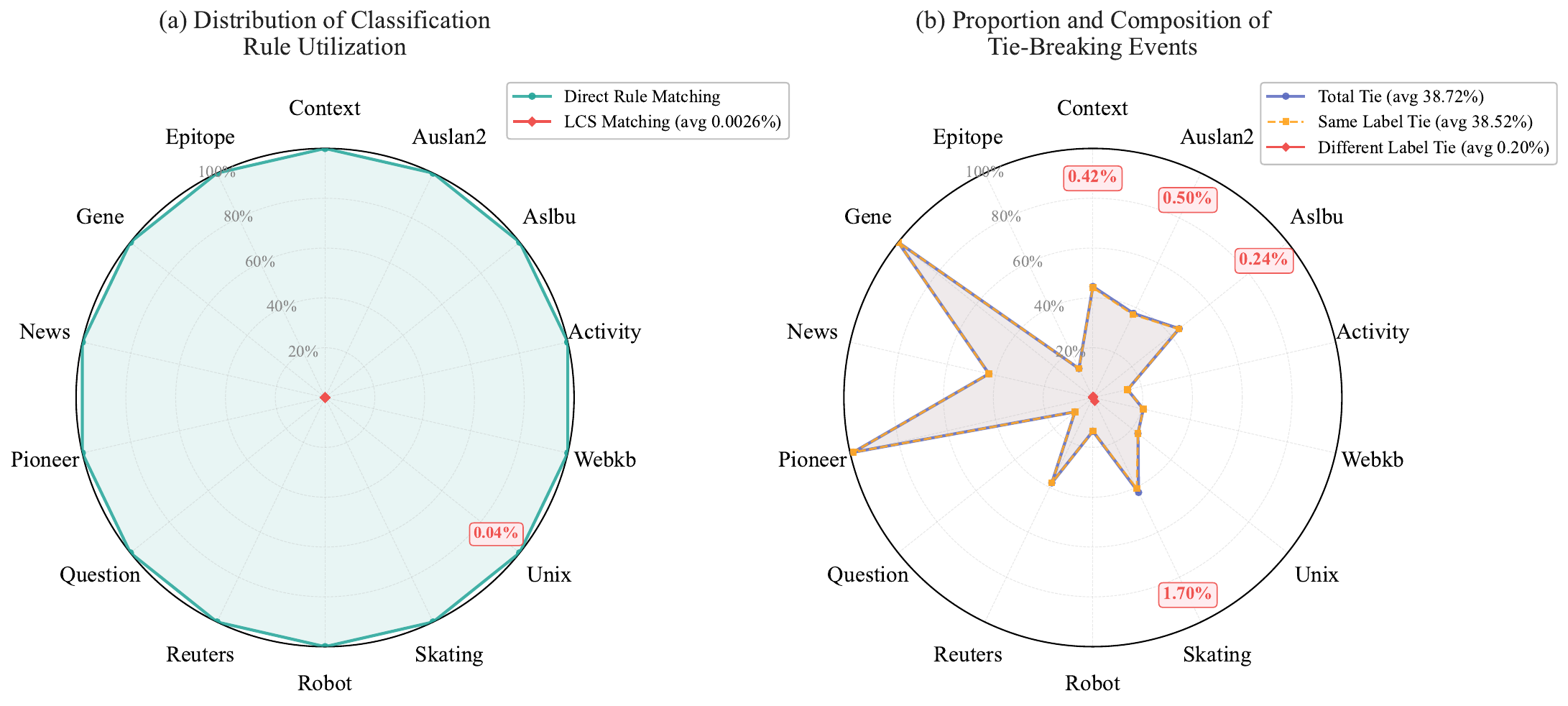}
            \caption{Analysis of rule utilization and tie-breaking events. (a) Proportion of test sequences classified by direct rule matching versus the LCS-based fallback strategy. (b) Proportion and composition of tie-breaking events.} \label{fig:lcs_tie}
        \end{figure}

Figure~\ref{fig:lcs_tie}(a) shows the distribution of rule utilization in our method. Overall, classification is dominated by direct rule matching, while the LCS-based fallback mechanism is triggered only in a negligible fraction of cases. On average, nearly all test sequences are classified by their local optimal rules derived from the precomputed frequency table, and only 0.0026\% of cases require the fallback strategy. These results indicate that the fallback mechanism has a negligible practical influence on the overall behavior of the proposed method. Since nearly all test sequences are classified through direct rule matching based solely on the precomputed statistics from the training data, the classifier behaves essentially as an inductive method in practice. The LCS-based fallback serves only as a safeguard for extremely rare cases.

Figure~\ref{fig:lcs_tie}(b) further reports the proportion and composition of tie-breaking cases among the highest-scoring rules. Although ties are not uncommon in terms of score values, the vast majority occur among rules sharing the same label. On average, 38.72\% of test sequences involve tie-breaking, and 38.52\% of test sequences correspond to same label ties that do not affect the final prediction. In contrast, ties among rules with different labels occur in only 0.20\% of cases on average, with the highest proportion being 1.70\% on the Skating data set. Among these different label ties, only about half require a further decision after majority voting over the labels, leading to an average of 0.10\% of cases where the final prediction depends on the predefined tie-breaking rule.

Overall, these results indicate that the prediction behavior of our method is highly stable in practice: direct matching overwhelmingly dominates the classification process, and the tie-breaking strategy rarely has a substantive influence on the final outcome.

\subsubsection{Memory Usage}

\begin{table}[h]
\centering
\caption{Memory usage during the pre-computing and prediction stages.}
\label{tab:memory}
\resizebox{\textwidth}{!}{%
\begin{tabular}{lrrr}
\toprule
Data set & \makecell{\#Distinct $k$-mers } & \makecell{Pre-computing Stage Memory (MB)} & \makecell{Prediction Stage Memory (MB)} \\
\midrule
Activity  & 584       & 0.19   & 0.23   \\
Aslbu     & 9,516     & 2.90   & 2.94   \\
Auslan2   & 313       & 0.10   & 0.11   \\
Context   & 6,461     & 2.10   & 2.12   \\
Epitope   & 15,556    & 4.89   & 4.96   \\
Gene      & 560       & 0.16   & 0.19   \\
News      & 1,128,724 & 371.21 & 372.28 \\
Pioneer   & 11,152    & 3.68   & 3.69   \\
Question  & 28,637    & 9.09   & 9.14   \\
Reuters   & 177,689   & 65.59  & 65.59  \\
Robot     & 46,821    & 16.22  & 16.23  \\
Skating   & 15,342    & 4.99   & 5.05   \\
Unix      & 62,985    & 20.79  & 20.97  \\
Webkb     & 827,365   & 284.33 & 284.67 \\
\bottomrule
\end{tabular}}
\end{table}

To further assess the practical feasibility of our method, Table~\ref{tab:memory} reports the number of distinct \(k\)-mers stored in the hash table and the peak RAM usage during both the pre-computing and predict stages.

As expected, the memory consumption of our method is mainly determined by the number of distinct \(k\)-mers extracted from the training sequences. With the maximum subsequence length fixed at 4, most data sets produce only a small number of distinct \(k\)-mers and therefore require less than 5\,MB of memory. For example, Auslan2 and Activity contain only 313 and 584 distinct \(k\)-mers, respectively. In contrast, for large-scale text data sets such as News and Webkb, the much larger vocabularies lead to 1,128,724 and 827,365 distinct \(k\)-mers, resulting in peak memory usage of 371.21\,MB and 284.33\,MB, respectively, during the pre-computing stage. Although the memory usage increases with vocabulary size, it remains below 400\,MB in all our experiments.

The prediction stage introduces only negligible additional memory, with a maximum increase of 1.07\,MB across all data sets. This is because prediction mainly reuses the hash table built in the pre-computing stage, while the LCS-based fallback mechanism is triggered only in a negligible fraction of cases, as shown in Section~\ref{sec:lcs_tie}.

Overall, the memory usage of our method is concentrated in the pre-computing stage and grows with the number of distinct \(k\)-mers. Therefore, memory may become a limiting factor for data sets with very large vocabularies or when larger maximum subsequence lengths are adopted.

\subsubsection{Case Study}
\begin{table*}[t]
\centering
\caption{Case study on the Context data set illustrating the prediction process of our method. Matched $k$-mer positions are highlighted in {\color{blue}blue} (correct class) and {\color{red}red} (wrong class).}
\label{tab:case_study}
\resizebox{1.1\textwidth}{!}{%
\begin{tabular}{c l c l l c c}
\toprule
Case & Sequence & True Label & \makecell{Highest Score $k$-mers} & Class Support & Score & Predict Label \\
\midrule
S1  & \texttt{2 6 10 22 44 12 8 50 51 43}            & class\,2
    & \texttt{\color{blue}50 57}
    & class\,2: 13/37, others: 0
    & 0.935
    & class\,2\,(\checkmark) \\
    & \texttt{48 45 46 47 43 19 24 15 32 45}          & & & & & \\
    & \texttt{49 46 {\color{blue}50 57} 61 62 63 58 64 51}          & & & & & \\
    & \texttt{16 34 47 20 25 43 37 41 38 42}          & & & & & \\
    & \texttt{45 9 10 33 55 3 7 12 88 4}              & & & & & \\
    & \texttt{8 1 5 9}                                 & & & & & \\
\midrule
S2  & \texttt{{\color{blue}2 6} 10 22 44 12 8 43 37 41}            & class\,4
    & \texttt{\color{blue}6 11}      & class\,4: 9/40, others: 0 & 0.922
    & class\,4\,(\checkmark) \\
    & \texttt{38 42 33 55 0 66 3 7 45 88}             &
    & \texttt{\color{blue}2 6 11}   & class\,4: 9/40, others: 0 & 0.922 & \\
    & \texttt{1 4 5 {\color{blue}2 6 11} 77 22 44 50}              & & & & & \\
    & \texttt{51 9 10 33 55 3 7 12 88 4}              & & & & & \\
    & \texttt{1 5}                                     & & & & & \\
\midrule
S3  & \texttt{2 6 10 22 44 12 43 {\color{blue}8 45 50}}             & class\,5
    & \texttt{\color{blue}8 45 50}          & class\,5: 1/38, others: 0 & 0.903
    & class\,5\,(\checkmark) \\
    & \texttt{{\color{red}51 48} 3 7 88 1 4 5 2 6}               &
    & \texttt{\color{red}45 50 51 48}      & class\,3: 1/38, others: 0 & 0.903 & \\
    & \texttt{3 7 88 4 1 5 2 6 49 50}                 & & & & & \\
    & \texttt{51 48 3 7 88 1 4 5 2 3}                 & & & & & \\
    & \texttt{6 7 88 4 1 5 2 6 3 7}                   & & & & & \\
    & \texttt{88 4 1 5 2 6 49 50 51 9}                & & & & & \\
    & \texttt{10 33 55 12 3 7}                         & & & & & \\
\midrule
S4  & \texttt{2 6 10 {\color{red}22 44 55 12} 85 86 {\color{red}66}}  & class\,4
    & \texttt{\color{red}66 77 8 44}       & class\,5: 1/38, others: 0 & 0.903
    & class\,5\,($\times$) \\
    & \texttt{{\color{red}77 8 44} 46 37 41 42 47 43 38}          &
    & \texttt{\color{red}22 44 55 12}      & class\,5: 1/38, others: 0 & 0.903 & \\
    & \texttt{45 3 7 46 88 1 4 5 2 6}                 & & & & & \\
    & \texttt{47 43 45 9 10 33 55 3 7 12}             & & & & & \\
    & \texttt{88 4 8 1 5 9}                            & & & & & \\
\bottomrule
\label{tab:case_study}
\end{tabular}%
}
\end{table*}

To further illustrate the interpretability of our method, Table~\ref{tab:case_study} presents four representative cases from the Context data set under a 4:1 train-test split, with \(\alpha = 0.9\) and \(u = 4\).

Cases S1 and S2 show typical successful predictions, where short and highly discriminative subsequences directly support the correct class. In S1, the 2-mer \((50\ 57)\) appears exclusively in training sequences from class 2, yielding a high score of 0.935 and leading to a correct prediction. In S2, two highest-scoring \(k\)-mers, \((6\ 11)\) and \((2\ 6\ 11)\), are tied, but both support class 4. As a result, the tie does not affect the final prediction, which remains correct.

Case S3 illustrates a rare different label tie, where two highest-scoring \(k\)-mers support class 5 and class 3, respectively. Despite their low support in the training data, both \(k\)-mers obtain high scores because they achieve perfect precision, and the scoring function places strong emphasis on precision when \(\alpha = 0.9\). Since the two labels receive equal support, the prediction is determined by the predefined tie-breaking rule, which in this case happens to select the correct class.

Case S4 shows a failure case in which the highest-scoring \(k\)-mers consistently support class 5, although the true label is class 4. Similar to S3, the high scores are mainly driven by precision rather than recall. This example indicates that a short matched subsequence may still provide only weak evidence for its assigned class when its support in the training data is extremely limited.

Combined with the statistical results in Section~\ref{sec:lcs_tie}, these examples suggest that the prediction behavior of our method is predominantly characterized by cases such as S1 and S2, where a short subsequence provides a direct and intuitive explanation for the assigned label. In contrast, ambiguous ties and failure cases such as S3 and S4 are much rarer.

\section{Conclusion}
\label{sect:c}
In this paper, we proposed a fast and interpretable sequence classification algorithm based on a lazy learning strategy, which aims to identify a local optimal rule for each test sequence. Each rule is composed of a short, ungapped, and discriminative subsequence together with its predicted class label, thereby enhancing the transparency of the classification decision. Extensive experiments on real-world data sets show that our algorithm achieves competitive predictive performance while maintaining good interpretability and high computational efficiency.

This study validates the feasibility and advantages of deploying a lazy rule learning strategy in interpretable sequence classification. We believe that these findings may offer useful guidance for developing interpretable classifiers for other types of non-structured data. At the same time, the present study has several limitations. First, the current model relies on short contiguous subsequences and may therefore be less effective when long-range or gapped dependencies are critical for classification. Second, although the fallback mechanism is triggered only in a negligible fraction of cases, it introduces a transductive component that is not ideal from a purely inductive perspective. Third, the memory usage of the pre-computing stage may increase substantially on large vocabulary data sets. Despite these limitations, the proposed framework provides a practical and transparent alternative for classification tasks involving textual, biological, and sensor-based sequences. In future work, we plan to develop a fully inductive fallback strategy, extend the model to capture longer or gapped discriminative patterns, and investigate more memory-efficient indexing and compression techniques for large-scale sequence data.

\section*{CRediT authorship contribution statement}
\textbf{Pengju Li}: Writing – original draft, Software, Methodology, Conceptualization. \textbf{Xinying Liu}: Writing – review \& editing, Data curation. \textbf{Mudi Jiang}: Validation. \textbf{Lianyu Hu}: Investigation. \textbf{Zengyou He}: Writing – review \& editing, Supervision, Resources, Project administration, Funding acquisition.

\section*{Declaration of generative AI use}
The authors declare that no generative AI tools, including those for text or image generation, were used in the preparation of this manuscript.

\section*{Acknowledgments}
    This work has been supported by the Natural Science Foundation of China under Grant No. 62472064.

\section*{References}

{\linespread{1.0} \selectfont
\small
\bibliographystyle{elsarticle-num}
\bibliography{cite}}

\newpage

\textbf{Pengju Li} received the BS degree in software engineering from Zhengzhou University, China, in 2024. He is currently working toward the MS degree in the School of Software at Dalian University of Technology, China. His research interests include data mining and its applications.

\textbf{Xinying Liu} received the MS degree in Applied Statistics from China University of Geosciences, China, in 2023. She is currently working toward the PhD degree in the School of Software at Dalian University of Technology. Her current research interests include machine learning and data mining.

\textbf{Mudi Jiang} received the MS degree in software engineering from Dalian University of Technology, China, in 2023. He is currently working toward the PhD degree in the School of Software at the same university. His current research interests include data mining and its applications.

\textbf{Lianyu Hu} received the M.S. degree in computer science from Ningbo University in 2019 and the Ph.D. degree in software engineering from Dalian University of Technology in 2025. He is currently a lecturer with the College of Information Science and Engineering, Henan University of Technology. His research interests include machine learning and data mining.

\textbf{Zengyou He}
received the BS, MS, and PhD degrees in computer science from Harbin Institute of Technology, China, in 2000, 2002, and 2006, respectively. He is currently a professor in the School of Software, Dalian University of Technology. His research interests include data mining and bioinformatics.

\end{document}